\documentclass[10pt,twocolumn,letterpaper]{article}
\ifdefined\pdfminorversion
\fi
\usepackage[pagenumbers]{cvpr}
\usepackage{cuted}
\usepackage{currfile}
\usepackage{caption}

\definecolor{linkblue}{rgb}{0.21,0.49,0.74}
\usepackage[pdfusetitle,breaklinks,colorlinks,allcolors=linkblue]{hyperref}

\title{ExFlow: Learning Executable Control Plans through Rollout-Grounded Training across Diverse World Models}
\author{%
  Jiaxiang Zhou\textsuperscript{1,}\thanks{These authors contributed equally and share first authorship.}\quad
  HaoRan Wang\textsuperscript{2,}\footnotemark[1]\quad
  Qiyuan Zhang\textsuperscript{3}\quad
  Xiao Liu\textsuperscript{1}\quad
  yiqun zhou\textsuperscript{1}\\[2pt]
  Fanqi Kong\textsuperscript{1}\quad
  Dehai Zhao\textsuperscript{1}\quad
  Ruoxiang Li\textsuperscript{4}\quad
  Ziming Zhao\textsuperscript{1,}\thanks{Corresponding author.}\\[5pt]
  {\normalsize\textsuperscript{1}Zhejiang University\qquad
   \textsuperscript{2}Northwest Polytechnical University}\\
  {\normalsize\textsuperscript{3}Xi'an University of Technology\qquad
   \textsuperscript{4}Shenzhen University}%
}
\hypersetup{pdfauthor={Jiaxiang Zhou, HaoRan Wang, Qiyuan Zhang, Xiao Liu, yiqun zhou, Fanqi Kong, Dehai Zhao, Ruoxiang Li, Ziming Zhao}}

\begin{document}
\maketitle
\begin{abstract}
Effective visual planning with limited candidate budgets requires both executable control plans and goal-conditioned proposals that lead to favorable outcomes. We present ExFlow, a two-stage rollout-grounded framework for frozen action-conditioned world models. Stage 1 learns compact executable plans through a trajectory recognizer and history-aware decoder, supervised by action reconstruction and recursive multi-step rollouts. With this interface fixed, Stage 2 trains a goal-conditioned Flow through complete candidate rollouts, combining soft best-of-$N$ optimization with Flow Matching and paired-teacher regularization. At inference, ExFlow generates candidates in parallel, evaluates their predicted consequences, and executes the lowest-cost plan with observation feedback.
On PushT, interface grounding reduces held-out recursive trajectory and endpoint errors by 59.8\% and 74.7\%, respectively. With the grounded interface fixed, proposal grounding raises Reacher success from 90.0\% to 98.8\%, averaged equally over candidate budgets $N \in \{2,4,8,16,32\}$. Across five LeWM tasks, ExFlow achieves 98.37\% macro-average success, outperforming all compared methods on every task. On four tasks, it delivers $61.8$--$84.0\times$ speedups over LeWM+CEM in batch-amortized cumulative online inference time. Adaptations to DINO-WM and JEPA-WM further demonstrate strong control performance and substantially reduced inference costs across diverse world-model architectures.
\end{abstract}
\section{Introduction}
\label{sec:introduction}

Learned world models enable visual planning by predicting action
consequences before execution
\citep{hafner2019planet,hafner2020dreamer,hansen2022tdmpc}.
However, converting those predictions into control often requires
iterative optimization of high-dimensional action sequences
\citep{rubinstein2004cem,nagabandi2018dynamics}.
Compact goal-directed proposals can reduce online search by
replacing repeated action-sequence refinement with selection from
a small set of learned plans. The challenge is to learn plans
that execute reliably over multiple steps and a proposal
distribution that supplies goal-reaching candidates within
a limited evaluation budget.

These requirements are linked by the execution interface that
maps plans to actions. Action reconstruction trains this mapping
on recorded histories, whereas candidate evaluation uses histories
recursively induced by decoded actions and model predictions.
Likewise, matching demonstrated plans provides behavioral
supervision but does not directly optimize the outcomes used
to select among generated candidates. We therefore use world-model
rollouts to ground both the execution interface and proposal
distribution in predicted multi-step consequences, aligning plan
learning with recursive execution and proposal learning with
finite-candidate selection.

We introduce \textbf{ExFlow}, a two-stage framework for learning
executable control plans with frozen action-conditioned world
models. In Stage 1, \emph{interface grounding} jointly trains
a trajectory recognizer and history-aware decoder with action
reconstruction and free-rollout trajectory and endpoint supervision.
In Stage 2, \emph{proposal grounding} optimizes a goal-conditioned
Flow through complete decoded candidate rollouts while keeping
the execution interface fixed. A soft best-of-$N$ objective
emphasizes favorable predicted outcomes; Flow
Matching~\citep{lipman2023flowmatching,tong2024cfm} and
paired-teacher regularization retain offline behavioral supervision.
At inference, ExFlow generates plans in parallel,
scores their decoded rollouts using the world model, and executes
the lowest-cost plan with observation feedback.

Stage-wise experiments on Reacher and PushT demonstrate
complementary gains in execution fidelity and proposal quality.
Interface grounding reduces held-out recursive endpoint errors
by 99.2\% and 74.7\%, respectively. With the grounded execution
interface fixed, proposal grounding raises mean success from
90.0\% to 98.8\% on Reacher and from 92.9\% to 93.9\% on PushT,
averaged equally over candidate budgets
$N \in \{2,4,8,16,32\}$.
At $N=32$, it also reduces the best predicted rollout cost and
final environment-state distance on both tasks.
Across five LeWM~\citep{maes2026lewm} tasks, ExFlow achieves
98.37\% macro-average success and ranks first on every task
among the compared methods; with only two candidates, it reaches
96.71\% across four tasks. Four-task benchmarks show
61.8--84.0$\times$ speedups over LeWM+CEM in batch-amortized
cumulative online inference time. Against 23 CEM configurations
per task, ExFlow achieves higher success with lower measured
inference time across the tested budgets. Adaptations to DINO-WM
and JEPA-WM yield substantial success and efficiency gains across
distinct world-model architectures, including PushT improvements
from 87\% to 98\% and Reach-Wall from 44\% to 93\%.

Our contributions are threefold:
\begin{itemize}
    \item \textbf{Rollout-grounded executable plan interfaces.}
    We learn compact plans and history-aware action decoding under
    recursively generated histories, providing an execution mapping
    shared by proposal learning, model-based evaluation, and
    feedback-driven control.

    \item \textbf{Selection-aligned proposal learning.}
    With the execution interface fixed, we train goal-conditioned
    Flow proposals through complete candidate rollouts, connecting
    soft best-of-$N$ learning to finite-candidate selection.

    \item \textbf{Efficient planning across world models.}
    Controlled ablations establish the roles of plan
    information, interface grounding, proposal grounding,
    and outcome-based selection; evaluations across LeWM,
    DINO-WM, and JEPA-WM demonstrate high success and
    substantially lower online inference cost.
\end{itemize}
\section{Related Work}
\label{sec:related-work}

\paragraph{Planning with Learned World Models.}
Latent dynamics reduce the cost of predicting from pixels
\citep{ha2018worldmodels,hafner2019planet,hafner2021dreamerv2}, while
probabilistic ensembles and short-horizon corrections address model error
\citep{chua2018pets,janner2019mbpo}, and visual-foresight systems optimize
actions directly through learned video prediction \citep{ebert2018visualforesight}.
Modern methods combine representation
learning and planning at scale \citep{hansen2024tdmpc2,schrittwieser2020muzero}.
Planning nevertheless commonly relies on iterative trajectory optimization,
including CEM, path-integral control, and online trajectory optimization
\citep{rubinstein2004cem,williams2016mppi,tassa2012trajectory}. ExFlow
retains rollout-based selection but replaces iterative action-space proposal
updates with one learned plan-space proposal. Its frozen backbone follows the
joint-embedding predictive view \citep{assran2023ijepa,bardes2024vjepa}, while
remaining explicitly conditioned on primitive actions.

\paragraph{Temporal Abstraction and Latent Actions.}
Options formalize temporally extended decisions \citep{sutton1999options}, and
unsupervised objectives discover diverse or dynamics-aware skills
\citep{eysenbach2019diayn,sharma2020dads}. Learned priors and offline primitive
discovery reuse trajectory structure to accelerate downstream control
\citep{pertsch2021spirl,ajay2021opal}. Play-based latent plans similarly encode
long-horizon behaviors \citep{lynch2020latentplans}. ExFlow learns a compact plan representation and a history-aware decoder through recursive action-conditioned world-model rollouts. The resulting execution interface connects offline trajectory supervision, outcome-driven proposal learning, and model-based candidate selection.

\paragraph{Generative Policies and Amortized Planning.}
Goal-conditioned learning can turn relabeled trajectories into direct policies
\citep{andrychowicz2017her,ghosh2020gcsl,schaul2015uvfa}, and sequence models
can represent return-conditioned behavior \citep{chen2021decisiontransformer,
janner2021trajectorytransformer}. Diffusion models provide expressive action or
trajectory distributions \citep{ho2020ddpm,song2021scoresde,
ajay2023decisiondiffuser,wang2023diffusionql,hansenestruch2023idql}.
Flow Matching instead learns a continuous-time vector field without simulating
the diffusion during training \citep{lipman2023flowmatching,
liu2023rectifiedflow,chen2018neuralode}. ExFlow generates compact executable
plans rather than raw action trajectories and verifies every generated
candidate with a frozen physical predictor. This differs from both a single
inverse-dynamics prediction \citep{pathak2017curiosity} and unverified
behavioral cloning \citep{florence2022ibc}, which also supplies the PushT
benchmark evaluated alongside the manipulation setting of Transporter Networks
\citep{zeng2021transporter}.

\section{ExFlow}
\label{sec:method}

\subsection{Overview and Finite-Budget Formulation}
\label{sec:problem-setup}
\label{sec:method-overview}

\begin{figure*}[t]
  \centering
  \includegraphics[width=0.9025\textwidth]{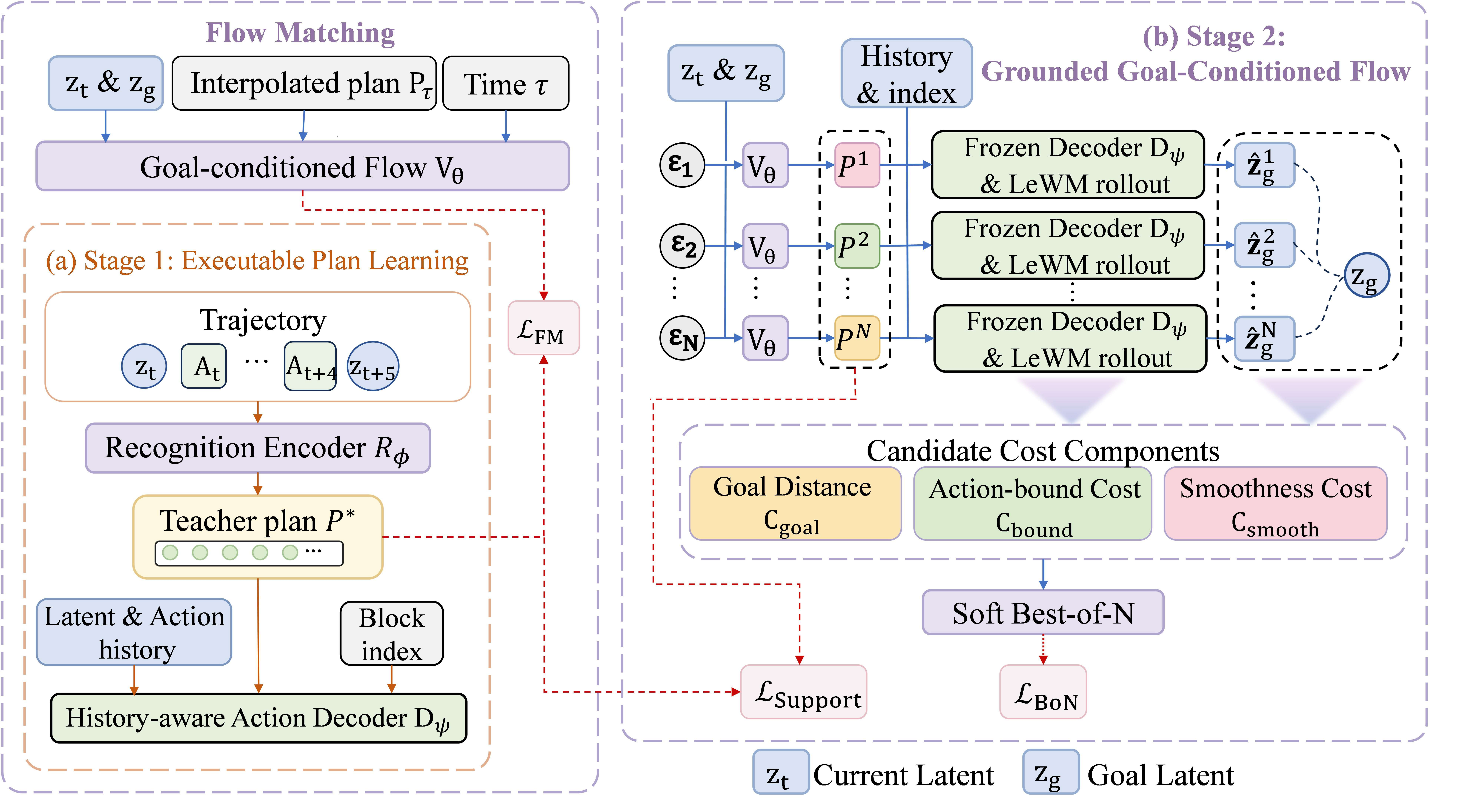}
  \caption{Two-stage training: Stage 1 learns the executable plan interface,
  and Stage 2 trains the grounded Flow proposal with a frozen decoder and LeWM.
  The trajectory labels in (a) count action blocks: the depicted sequence
  corresponds to $\bar z_0,u_1,\ldots,u_K,\bar z_K$ with $K=5$.}
  \label{fig:stage1-stage2-training}
\end{figure*}

ExFlow learns an executable plan interface for goal-conditioned
planning with a frozen LeWM encoder and action-conditioned
predictor~\citep{maes2026lewm}.
As illustrated in Fig.~\ref{fig:stage1-stage2-training},
Stage 1 performs \emph{interface grounding}, jointly training a recognizer
and history-aware decoder through action reconstruction and free rollouts.
Stage 2 performs \emph{proposal grounding}, training a goal-conditioned
Flow through the outcomes of its samples with the interface fixed.
The same action-conditioned world model provides outcome supervision
for both stages and verifies candidates at inference.

Given current and goal observations $o_t$ and $o_g$, let
$z_t=E(o_t)$ and $z_g=E(o_g)$ denote their latent representations.
Primitive actions $a_s\in\mathbb{R}^{D_a}$ are grouped into blocks
$u_j=(a_{t+(j-1)F},\ldots,a_{t+jF-1})\in\mathbb{R}^{F\times D_a}$.
Conditioned on latent/action history $h_t=(h_t^z,h_t^a)$,
the decoder expands an executable plan $p\in\mathbb{R}^{D_p}$
into $K$ action blocks spanning $H=KF$ primitive steps.
An $M$-token plan spans $MKF$ steps, with each token decoded
from the history reached after the preceding token.

At each planning call, the Flow proposal generates $N$ candidate
plans in parallel. Each candidate is decoded and scored through
a frozen LeWM rollout. With verification budget $B=N$, the
finite-budget objective is to select
$n^\star=\arg\min_{1\leq n\leq N}c_n$, where $c_n$ is the
predicted rollout cost. Verification requires $NK$ world-model
transitions for a single-token plan and $NMK$ for an
$M$-token plan.

\paragraph{Information Boundary.}
The recognizer $R_\phi$ constructs teacher plans $p^*$ from
recorded future state--action segments during training and is
frozen to provide supervision in Stage 2.
At deployment, the Flow generates plans from noise conditioned
on the current and goal latents, their difference, and the
requested horizon; the recognizer and recorded future segments
are not used.
The decoder conditions only on the plan, latent/action history,
and block index. Histories incorporate model predictions during
rollouts and observation feedback during execution.
LeWM predicts latent transitions from decoded primitive-action
blocks throughout training and inference.

\subsection{Stage 1: Interface Grounding}
\label{sec:stage1}

For a training segment, let $\bar z_j=z_{t+jF}$, $j=0,\ldots,K$,
denote the recorded latent at action-block boundary $j$.
The recognizer $R_\phi$ constructs
the teacher plan
$p^*=R_\phi(\bar z_{0:K},a_{t:t+H-1})$.
Transition token $j$ combines the current latent $\bar z_{j-1}$,
the aligned action block $u_j$, and the resulting latent change
$\bar z_j-\bar z_{j-1}$. These components are normalized and
projected before a Transformer aggregates the $K$ tokens into
a compact executable plan $p^*\in\mathbb{R}^{D_p}$.
The plan thus integrates action--transition structure across
the complete segment, rather than encoding only its endpoint.

The history-aware decoder expands the plan into successive
action blocks:
\begin{equation}
  \hat u_j=D_\psi(h_j,p^*,j), \qquad j=1,\ldots,K,
  \label{eq:decoder}
\end{equation}
where $\hat u_j\in\mathbb{R}^{F\times D_a}$ and $h_j$ contains recent
latent states and their aligned past action blocks before block $j$.
The plan provides segment-level control
information, while the history and block index condition
decoding on the execution context and progress within the plan.

We train this interface through action reconstruction and
free-rollout grounding. Teacher-forced reconstruction predicts
$\hat u_j$ to match recorded action blocks $u_j$ from their recorded
latent/action histories. For free-rollout grounding, the decoder recursively
generates action blocks $\hat u_j$ that are passed to the frozen LeWM
predictor. The predicted latent and decoded action block are
then appended to the history for the next decoding step.
Trajectory and endpoint losses align the resulting rollout
with the recorded latent sequence, training the decoder under
histories induced by its own actions and model predictions.
Action reconstruction supplies supervision at recorded contexts;
interface grounding additionally constrains recursive execution
across the complete action chunk.

We first optimize $R_\phi$ and $D_\psi$ with action reconstruction
and bound regularization, then progressively introduce rollout
grounding. The full Stage-1 objective is
\begin{equation}
 \mathcal{L}_{\mathrm{S1}}=\mathcal{L}_{\mathrm{act}}+
 \lambda_b\mathcal{L}_{\mathrm{bound}}+
 0.5\mathcal{L}_{\mathrm{traj}}+\mathcal{L}_{\mathrm{end}}.
 \label{eq:stage1}
\end{equation}
Here, $\mathcal{L}_{\mathrm{act}}$ is the teacher-forced Huber
loss between $\hat u_j$ and $u_j$, and $\mathcal{L}_{\mathrm{bound}}$
penalizes raw-action limit violations before clipping.
The variance-normalized losses $\mathcal{L}_{\mathrm{traj}}$
and $\mathcal{L}_{\mathrm{end}}$ align the complete predicted
latent trajectory and its endpoint with the recorded block-boundary
latents $\bar z_{1:K}$ and endpoint $\bar z_K=z_{t+H}$, respectively.
Rollout gradients propagate through the frozen LeWM predictor
to update both $R_\phi$ and $D_\psi$.
Stage 1 thus learns the plan representation and its execution mapping
against both demonstrated actions and predicted state evolution.
Section~\ref{sec:stagewise-grounding} measures recursive execution accuracy
and downstream control under the different grounding configurations.

\subsection{Stage 2: Proposal Grounding}
\label{sec:stage2}

Stage 2 aligns goal-conditioned plan generation with
model-based selection from finite candidate sets.
With $R_\phi$, $D_\psi$, and LeWM fixed, we train the Flow
proposal using teacher-plan supervision and differentiable
rollout costs.

Let $\chi_t=(z_t,z_g,z_g-z_t,e_H)$ denote the conditioning
information, where $e_H$ encodes the requested horizon.
For Gaussian noise $p_0$ and flow time
$\tau\sim\mathcal{U}[0,1]$, we interpolate
$p_\tau=(1-\tau)p_0+\tau p^*$ and train the Transformer
vector field $v_\theta$ with conditional Flow
Matching~\citep{lipman2023flowmatching}:
\begin{equation}
 \mathcal{L}_{\mathrm{FM}}
 =
 \mathbb{E}\left\|
 v_\theta(p_\tau,\tau;\chi_t)-(p^*-p_0)
 \right\|_2^2.
 \label{eq:flow-matching}
\end{equation}

To guide proposal learning by predicted control outcomes,
we generate $N_{\mathrm{tr}}=8$ plans $p^{(n)}$ per training
condition by integrating $v_\theta$ from Gaussian noise.
Each plan is recursively decoded into primitive-action
blocks $\hat u_j^{(n)}$ and rolled out through the frozen
LeWM. Its predicted outcome is scored by
\begin{equation}
 c_n=
 \frac{1}{D_z}\left\|\hat z_{\mathrm{end}}^{(n)}-z_g\right\|_2^2
 +\lambda_{\mathrm{bd}}c_{\mathrm{bound}}^{(n)}
 +\lambda_{\mathrm{sm}}c_{\mathrm{smooth}}^{(n)},
 \label{eq:candidate-cost}
\end{equation}
where $\hat z_{\mathrm{end}}^{(n)}$ is the predicted endpoint
over the candidate's complete planning horizon and $D_z$
is its latent dimensionality.
The bound penalty measures raw-action limit violations
before clipping, and the smoothness penalty measures the
mean squared change between adjacent primitive actions.
We use $\lambda_{\mathrm{bd}}=\lambda_{\mathrm{sm}}=0.01$.

For $D_p$-dimensional plans, we combine a temperature-controlled
soft best-of-$N$ objective with teacher-plan regularization:
\begin{equation}
 \begin{aligned}
 \mathcal{L}_{\mathrm{BoN}}
 &=-T\,\mathbb{E}\log\!\left[
 \frac{1}{N_{\mathrm{tr}}}
 \sum_{n=1}^{N_{\mathrm{tr}}}e^{-c_n/T}
 \right],\\
 \mathcal{L}_{\mathrm{support}}
 &=\mathbb{E}\!\left[
 \frac{1}{N_{\mathrm{tr}}D_p}
 \sum_{n=1}^{N_{\mathrm{tr}}}
 \left\|p^{(n)}-p^*\right\|_2^2
 \right].
 \end{aligned}
 \label{eq:stage2-regularizers}
\end{equation}
The soft minimum emphasizes low-cost candidates in the
grounding gradient, aligning proposal learning with
minimum-cost selection at deployment.
Teacher-plan regularization anchors generated plans to
the recorded teacher representations.
With $T=0.1$ and a grounding coefficient
$\gamma_s$ that increases linearly from zero to one,
the Stage-2 objective is
\begin{equation}
 \mathcal{L}_{\mathrm{S2}}
 =
 \mathcal{L}_{\mathrm{FM}}
 +\gamma_s\left(
 0.1\mathcal{L}_{\mathrm{BoN}}
 +0.05\mathcal{L}_{\mathrm{support}}
 \right).
 \label{eq:stage2}
\end{equation}
Rollout-cost gradients propagate through the frozen
decoder and world model to optimize the Flow proposal.
Because the interface is fixed, these gradients reshape the candidate
distribution while preserving the learned plan-to-action mapping.
Proposal grounding therefore connects the outcomes of generated plans
to the distribution from which deployment-time candidates are sampled.

\subsection{Plan Selection and Execution}
\label{sec:inference}

\begin{figure*}[t]
  \centering
  \includegraphics[width=0.95\textwidth]{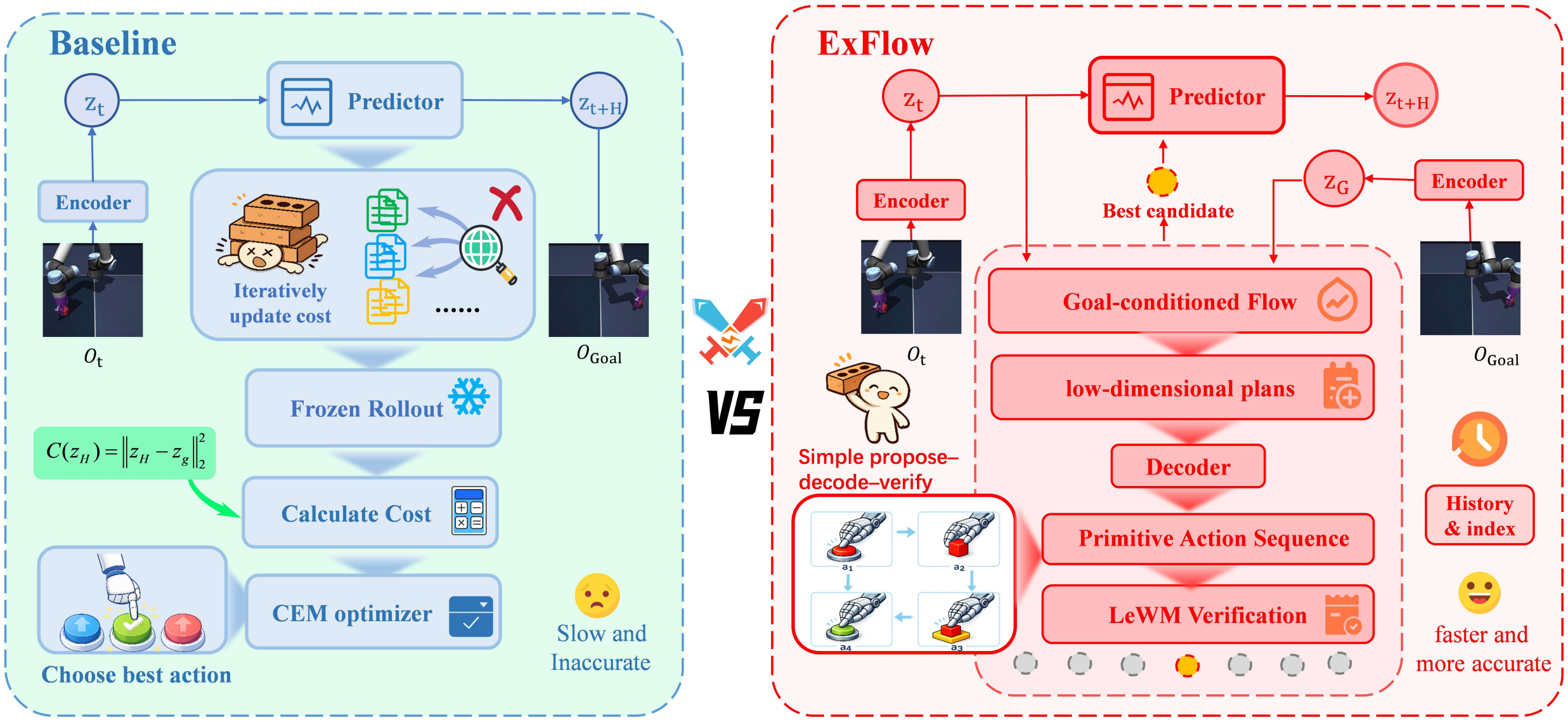}
  \caption{Iterative raw-action CEM versus batched ExFlow inference.}
  \label{fig:inference}
\end{figure*}

At inference, ExFlow generates $N$ candidate plans in
parallel, decodes them into primitive-action blocks,
and verifies every candidate through a complete
frozen-LeWM rollout. The plan with the lowest cost
in Eq.~\ref{eq:candidate-cost} is selected for execution.
For the main LeWM configurations, batched Heun sampling uses
8 NFE on the 25-step tasks and 16 NFE on Wall.
This propose--decode--verify procedure replaces iterative
action-space search with efficient executable-plan
generation while retaining explicit model-based
verification (Fig.~\ref{fig:inference}).

In the main LeWM experiments, the selected plan guides
feedback-driven execution over its planning horizon. Every five
primitive actions,
the latest observation and executed action block update
the decoder's history, enabling the next action block
$\hat u_j$ to respond to the current execution state.
If the goal remains unreached at the horizon boundary,
ExFlow generates and verifies a new candidate set.
This combines observation-responsive action generation
with amortized planning across multiple action blocks.

\raggedbottom
\setlength{\dbltextfloatsep}{8pt plus 2pt minus 2pt}
\section{Experiments}
\label{sec:experiments}

\subsection{Experimental Setup}
\label{sec:experimental-setup}

We follow the original LeWorldModel (LeWM) data and evaluation settings~\citep{maes2026lewm} across five visual-control tasks: TwoRoom and Wall navigation, PushT manipulation, Cube manipulation, and Reacher control. TwoRoom, Wall, PushT, and Reacher have 2-D action spaces, while Cube uses 5-D actions. For TwoRoom, PushT, Cube, and Reacher, we evaluate 200 cases per seed with a 25-step goal offset. Wall uses 100 simulator-generated cases per seed. Planning horizons are 25 primitive actions for the first four tasks and 40 for Wall, with execution budgets of 50 and 80 actions, respectively. 
ExFlow employs 12-dimensional executable plan representations for TwoRoom, PushT, and Reacher, 16-dimensional representations for Cube, and two 12-dimensional plan tokens for Wall. Success is measured using the environment-native criteria.

All methods in the main LeWM comparison follow the original LeWM data configuration and are evaluated on identical cases under the same success criteria and environment-action budgets. ExFlow and the baselines use the same training trajectories. Candidate budgets are selected on separate validation cases and fixed for final evaluation. ExFlow is independently trained with seeds 42, 123, and 456 on each task and evaluated with corresponding seeds. Learned baselines are trained with seed 42 and evaluated across all three seeds; we report mean success. The controlled component and stage-wise studies use seed 42 and a fixed 200-case set, with training and checkpoint pairing specified for each intervention. During execution, ExFlow incorporates observation feedback every five primitive actions and replans at horizon boundaries if the goal remains unreached.

\subsection{Baselines}
\label{sec:baselines-implementation}

We compare ExFlow with goal-conditioned inverse dynamics
(GC-IDM)~\citep{nguyen2026gcidm}, conditional optimal-transport Flow
Matching (COT Policy)~\citep{sochopoulos2025cot}, Diffusion Policy
(DP)~\citep{chi2023diffusionpolicy,chi2025diffusionpolicy},
LeWM+CEM~\citep{maes2026lewm,rubinstein2004cem}, Model Predictive Path
Integral control (MPPI)~\citep{williams2016mppi}, reachability-corrected
latent world models (RC-aux)~\citep{li2026predictive}, and
DINO-WM~\citep{zhou2025dinowm}. LeWM+CEM and MPPI optimize
primitive-action sequences through the frozen LeWM predictor;
CEM uses the original LeWM planning configuration.

\setlength{\textfloatsep}{12pt plus 2pt minus 2pt}

\subsection{Configured Planning Performance}
\label{sec:planning-performance}

\begin{figure}[!htbp]
  \centering
  \includegraphics[width=0.95\columnwidth]{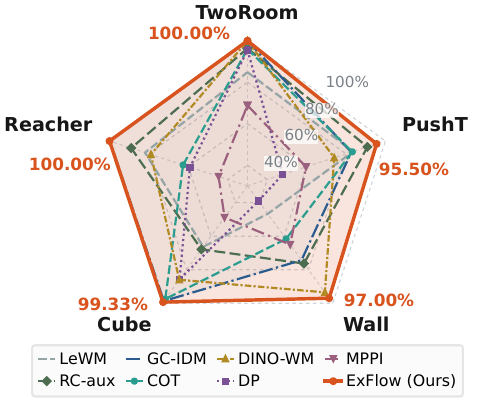}
  \caption{Environment success within 50 primitive actions on TwoRoom,
  PushT, Cube, and Reacher, and 80 on Wall.}
  \label{fig:configured-success}
\end{figure}

Figure~\ref{fig:configured-success} compares ExFlow
with inverse-dynamics, generative-policy, and world-model-based
planning baselines. ExFlow achieves the highest success
rates among all compared methods across all five tasks, with a
macro-average of 98.37\%, compared with 91.10\% for GC-IDM
and 72.70\% for LeWM+CEM. 

The advantage is particularly evident on PushT, where
successful manipulation requires coordinating contact
placement, pushing direction, and final object pose.
Rather than predicting actions locally, ExFlow generates
executable multi-step plans and verifies their predicted
outcomes through frozen LeWM rollouts, achieving 95.50\%
success and outperforming GC-IDM by 12.83 percentage points.
On Wall, ExFlow reaches 97.00\% success, exceeding the strongest
compared baseline by 3.50 points.
Success further increases from 92.17\% to 95.50\% on PushT
and from 96.33\% to 100.00\% on Reacher as the candidate
budget increases.

\begin{figure}[!htbp]
  \centering
  \includegraphics[width=0.855\columnwidth]{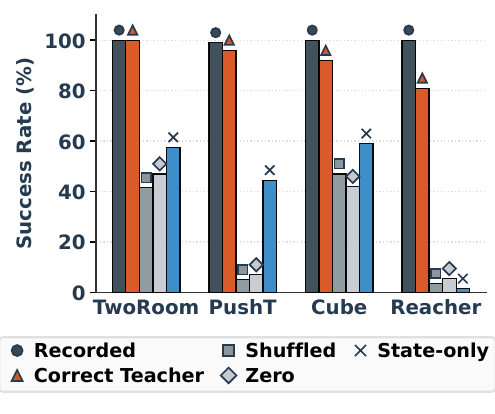}
  \caption{Stage 1 success under recorded-action, teacher-plan, and
  plan-removed controls on 200 cases per task.}
  \label{fig:teacher-plan}
\end{figure}

\subsection{Executability of the Plan Bottleneck}
\label{sec:plan-executability}

Figure~\ref{fig:teacher-plan} tests Stage-1 plan use with teacher plans
inferred from recorded future segments. With LeWM,
correct plans achieve 100\%, 96\%, 92\%, and 81\% success within 25 actions
on TwoRoom, PushT, Cube, and Reacher, respectively, exceeding the strongest
shuffled, zero-plan, or state-only control by 33.0--75.5 percentage points.
Within-task shuffling reduces success to 5.0\% on PushT and 3.5\% on
Reacher. With DINO-WM, swapping teacher plans across cases with the
decoder fixed lowers success from 94\% to 6\% on PushT and from 96\%
to 20\% on WALL.

\begin{figure}[!htbp]
  \centering
  \includegraphics[width=0.893\columnwidth]{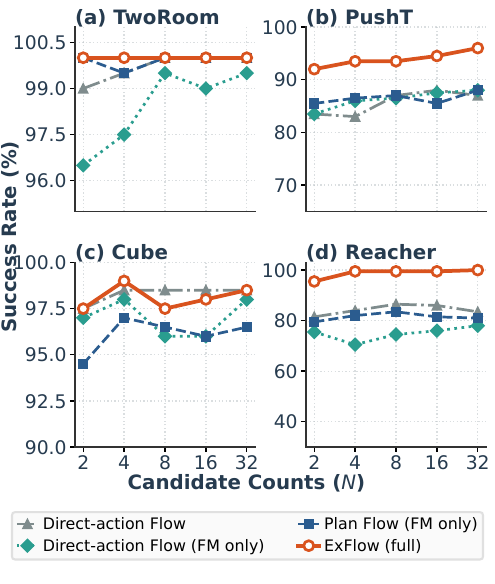}
  \caption{Executable plan and rollout-grounding ablations across four LeWM environments, evaluated with seed 42.}
  \label{fig:component-ablation}
\end{figure}

\subsection{Plan Representation and Stage-Wise Grounding}
\label{sec:ablations}

\paragraph{Representation and proposal training.}

To examine the complementary contributions of executable plan
representations and rollout grounding, we evaluate four Flow-based
variants along two dimensions: action representation and proposal
grounding. \textbf{Direct-action Flow (FM only)} generates
primitive-action blocks without rollout grounding, whereas
\textbf{Direct-action Flow} incorporates rollout grounding in
the primitive-action space. \textbf{Plan Flow (FM only)}
uses the learned executable plan interface without proposal
grounding, while \textbf{ExFlow (full)} combines both
components. All variants are evaluated on identical cases
with matched candidate budgets, observation feedback,
horizon-level replanning, and a 50-step environment budget.
These FM-only baselines omit support regularization; the stage-wise
grounding study retains it to isolate rollout grounding.

Figure~\ref{fig:component-ablation} shows that full ExFlow outperforms
all three alternatives on PushT and Reacher at every evaluated budget.
At $N=B=32$, it reaches 96.0\% and 100.0\% success, respectively.
The grounded Stage-2 objective improves over Plan Flow (FM only)
by 8.0 and 19.0 percentage points, while the executable plan
representation improves over grounded Direct-action Flow by 9.0
and 16.5 points. ExFlow also achieves 100\% on TwoRoom throughout the
budget sweep and 97.5--99.0\% on Cube, exceeding Plan Flow (FM only)
on Cube at every budget. These ablations demonstrate the complementary
benefits of executable plan representations and rollout-grounded
proposal learning for successful control under finite candidate budgets.

\paragraph{Stage-wise grounding.}
\label{sec:stagewise-grounding}
We isolate interface and proposal grounding on Reacher and PushT:
A uses neither, B grounds the interface, C grounds the proposal,
and D grounds both. A/C use reconstruction-trained interfaces;
B/D share a rollout-grounded interface. Stage 2 fixes each interface
and matches Flow Matching, paired-teacher regularization, and warmup.
All variants use world-model selection on the same 200 seed-42 cases
per task, with $N=B$, eight Flow evaluations per planning call,
a 50-action budget, and feedback every five actions.

\begin{table}[t]
  \centering
  {\small\setlength{\tabcolsep}{8pt}
  \begin{tabular}{@{}lrr@{}}
    \toprule
    Grounding (S1/S2) & Reacher & PushT \\
    \midrule
    Off / Off & 23.2 & 88.4 \\
    On / Off  & 90.0 & 92.9 \\
    Off / On  & 65.9 & 89.4 \\
    On / On   & \textbf{98.8} & \textbf{93.9} \\
    \bottomrule
  \end{tabular}}
  \caption{Stage-wise grounding: mean success (\%) over
  $N\in\{2,4,8,16,32\}$, weighted equally, on 200 seed-42
  cases per task. Rows correspond to A--D.}
  \label{tab:stagewise-grounding}
\end{table}

With the grounded interface fixed, proposal grounding raises
budget-averaged success from 90.0\% to 98.8\% on Reacher and
from 92.9\% to 93.9\% on PushT
(Table~\ref{tab:stagewise-grounding}). Full ExFlow achieves
the highest success at every evaluated budget on both tasks,
demonstrating the complementary benefits of interface and
proposal grounding.

\paragraph{Interface and candidate diagnostics.}
Table~\ref{tab:stagewise-diagnostics} evaluates each interface with its
own recognizer on 2,048 held-out windows per task, with history
capacity $Q=3$. Rollout errors are normalized by training-set
latent variance.

\begin{table}[t]
  \centering
  {\small\setlength{\tabcolsep}{3.5pt}
  \begin{tabular}{@{}llrrr@{}}
    \toprule
    \multicolumn{5}{c}{Interface: validation errors $\downarrow$} \\
    \midrule
    Task & S1 & Action Huber & Trajectory & Endpoint \\
    Reacher & Off & \textbf{0.2530} & 0.8115 & 1.5164 \\
            & On  & 0.2633 & \textbf{0.0348} & \textbf{0.0118} \\
    PushT   & Off & \textbf{0.0313} & 0.0375 & 0.0685 \\
            & On  & 0.0375 & \textbf{0.0151} & \textbf{0.0173} \\
    \bottomrule
  \end{tabular}

  \smallskip
  \begin{tabular}{@{}lrrrr@{}}
    \toprule
    \multicolumn{5}{c}{Candidate and execution diagnostics, $N=32$} \\
    \midrule
    S1/S2 & \multicolumn{2}{c}{Reacher} & \multicolumn{2}{c}{PushT} \\
          & Cost & $L_2$ (rad) & Cost & $L_2$ \\
    Off / Off & 0.77735 & 0.5364 & 0.03783 & 69.64 \\
    On / Off  & 0.01677 & 0.0555 & 0.03021 & 61.88 \\
    Off / On  & 0.14304 & 0.0792 & 0.03821 & 67.96 \\
    On / On   & \textbf{0.01278} & \textbf{0.0461}
              & \textbf{0.02774} & \textbf{59.02} \\
    \bottomrule
  \end{tabular}}
  \caption{Interface fidelity and candidate outcomes (lower is better).
  Top: teacher-forced action Huber and variance-normalized teacher-plan
  rollout errors. Bottom: mean minimum total cost among the initial
  32 candidates and final state $L_2$; Reacher uses joint positions
  (rad), and PushT uses its original state coordinates.}
  \label{tab:stagewise-diagnostics}
\end{table}

Interface grounding reduces recursive trajectory/endpoint errors by
95.7\%/99.2\% on Reacher and 59.8\%/74.7\% on PushT.
With this grounded interface fixed, proposal grounding further lowers
the best predicted rollout cost and final environment-state distance
on both tasks (B to D, $N=32$), linking improved rollout fidelity
and candidate quality to the control gains in
Table~\ref{tab:stagewise-grounding}.

\begin{figure}[!htbp]
  \centering
  \includegraphics[width=0.893\columnwidth]{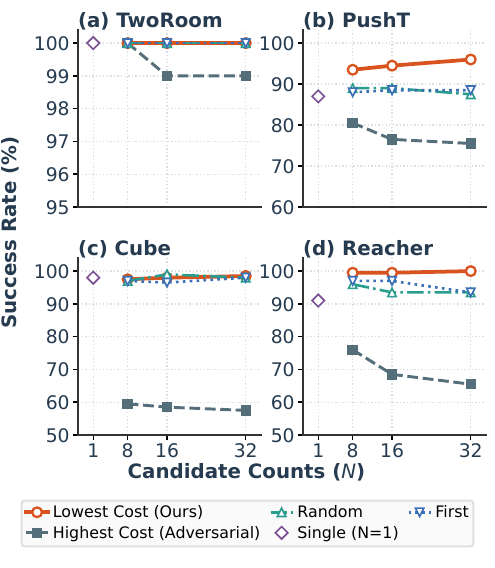}
  \caption{Verifier-selection ablations across four LeWM environments (seed 42), with single-candidate execution as a reference.}
  \label{fig:verifier-selection}
\end{figure}

\subsection{Causal Verifier Selection}
\label{sec:verifier-selection}

Figure~\ref{fig:verifier-selection} isolates verifier-based selection
under matched candidate sets and execution budgets. Cost-guided
selection outperforms random and first-candidate selection on PushT
and Reacher at every evaluated budget, reaching 96.0\% and 100.0\%
success at $N=B=32$. At $N=B=16$, reversing the cost ranking reduces
success by 1.0, 18.0, 39.5, and 31.0 percentage points on TwoRoom,
PushT, Cube, and Reacher, respectively. These selection interventions show that
predicted rollout costs identify candidates with stronger execution
outcomes, making verification an effective complement to
goal-conditioned proposal generation.

\begin{figure}[!htbp]
  \centering
  \includegraphics[width=0.95\columnwidth]{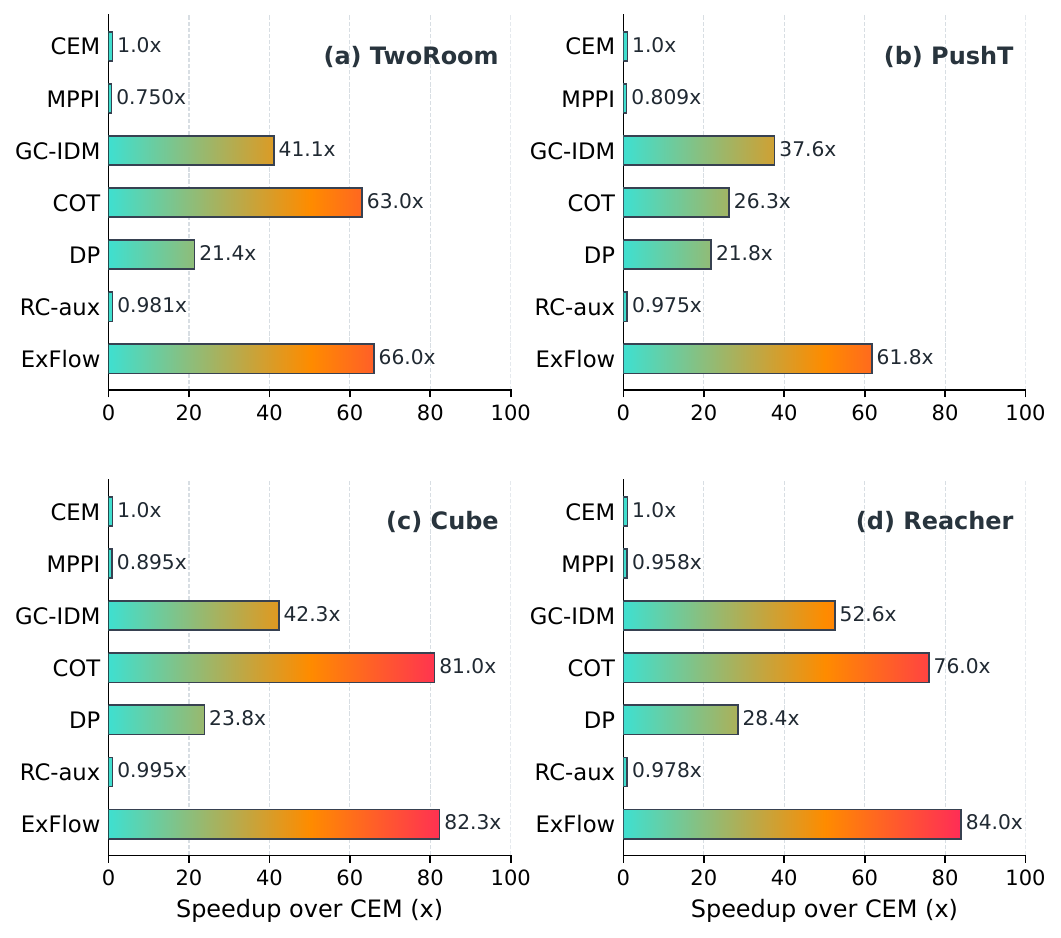}
  \caption{CEM-normalized speedup across four LeWM environments (200 cases per task).}
  \label{fig:inference-efficiency}
\end{figure}

\begin{figure*}[t]
  \centering
  \includegraphics[width=\textwidth]
    {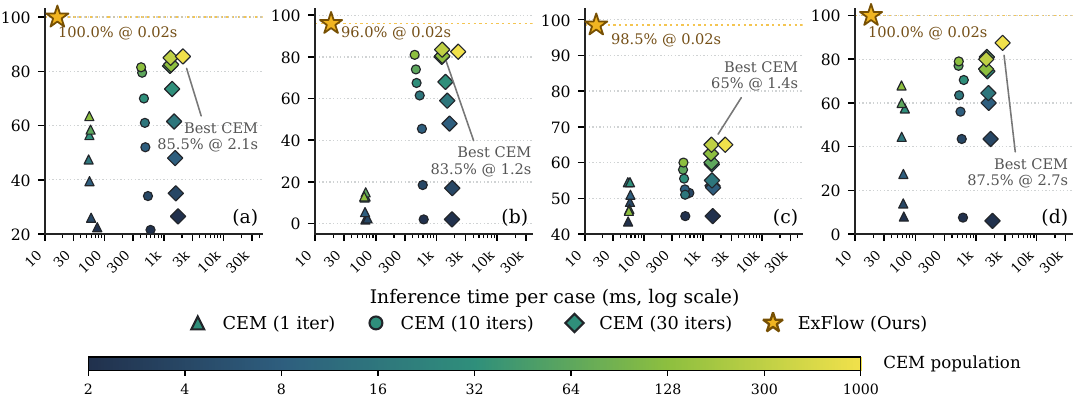}
  \caption{\textbf{Success--inference-time trade-off across four
  LeWM environments (seed 42).}
  (a) TwoRoom, (b) PushT, (c) OGBench-Cube, and (d) Reacher.
  Time denotes $\bar{T}_{\mathrm{online}}$ in ms/case.
  ExFlow achieves higher success and lower time than all 23
  evaluated CEM configurations on each task.}
  \label{fig:cem-compute-vs-success}
\end{figure*}

\subsection{Online Inference Efficiency}
\label{sec:efficiency-robustness}

We report batch-amortized cumulative online inference time per case,
$\bar{T}_{\mathrm{online}}$, including planning and feedback inference
but excluding environment stepping and rendering. Methods share test
cases and hardware within each comparison.

Figure~\ref{fig:inference-efficiency} compares seven methods on an
RTX 4080 SUPER.
ExFlow achieves $\bar{T}_{\mathrm{online}}$ of 16.1, 18.4, 15.5,
and 18.4 ms/case on TwoRoom, PushT, Cube, and Reacher, respectively,
yielding 66.0, 61.8, 82.3, and 84.0$\times$ speedups over LeWM+CEM.
These are the lowest measured times on all four tasks among the
compared methods, including MPPI, GC-IDM, COT, DP, and RC-aux.

LeWM+CEM uses 300 samples and 30 optimization iterations, whereas
ExFlow generates and verifies $N=B=32$ executable plans with a
batched 8-NFE Flow solve.
ExFlow thus replaces repeated action-space refinement with learned
plan proposals while preserving world-model evaluation of every
candidate.

Figure~\ref{fig:cem-compute-vs-success} further evaluates 23 CEM
population--iteration configurations per task, covering 1, 10,
and 30 iterations and populations from 2 to 1000.
ExFlow ($N=B=32$) achieves both higher success and lower
$\bar{T}_{\mathrm{online}}$ than every evaluated CEM configuration
on all four tasks, demonstrating a consistent
success--inference-time advantage across the tested CEM budgets.

\subsection{Adaptation Across World-Model Families}
\label{sec:dinowm-adaptation}

We extend ExFlow
to DINO-WM~\citep{zhou2025dinowm} and
JEPA-WM~\citep{terver2026jepawm}.
Comparisons use matched test cases and task-specific action budgets,
with timing measured under Sec.~\ref{sec:efficiency-robustness}.
Each CEM baseline follows its backbone's official planning
configuration.

For DINO-WM, ExFlow is trained on the same offline trajectories as
the world model, using its frozen predictor for rollout-grounded
training and candidate verification in the spatial patch latent space.
Table~\ref{tab:dinowm-candidate-budget} shows that ExFlow matches
CEM's 100.0\% success on TwoRoom and reaches 98.0\% on PushT
and 97.5\% on WALL, improving the latter two tasks by 11.0 and
4.0 percentage points.
Its $\bar{T}_{\mathrm{online}}$ ranges from 0.045 to 0.375 s/case,
yielding $19.67$--$241.90\times$ speedups over DINO-WM+CEM.

For JEPA-WM, ExFlow samples eight four-token plans,
decodes them into primitive actions, and evaluates every candidate
through the frozen action-conditioned predictor.
The lowest-cost plan is executed with observation feedback
every five steps.
Under a common 100-action budget, ExFlow achieves 89.0\% and
93.0\% success on MetaWorld Reach and Reach-Wall, improvements
of 13.0 and 49.0 percentage points over JEPA-WM+CEM
(Table~\ref{tab:jepawm-metaworld}).
The corresponding $\bar{T}_{\mathrm{online}}$ values are 1.352
and 1.345 s/case, yielding speedups of $123.49\times$ and
$127.17\times$, respectively.
Together, the LeWM, DINO-WM, and JEPA-WM results demonstrate
a consistent success--inference-time advantage over their CEM
planners, highlighting ExFlow's scalability across diverse
world-model representations.

\begin{table}[t]
  \centering
  {\setlength{\tabcolsep}{1.9pt}
  \small
  \begin{tabular}{@{}lrrrrr@{}}
    \toprule
    & \multicolumn{2}{c}{DINO-WM+CEM}
    & \multicolumn{3}{c}{ExFlow} \\
    \cmidrule(lr){2-3}\cmidrule(lr){4-6}
    Task
    & \shortstack{Success\\(\%)}
    & \shortstack{Online time\\(s/case)}
    & \shortstack{Success\\(\%)}
    & \shortstack{Online time\\(s/case)}
    & Speedup \\
    \midrule
    TwoRoom
    & \textbf{100.0} & 10.816
    & \textbf{100.0} & \textbf{0.045} & $241.90\times$ \\
    PushT
    & 87.0 & 14.189
    & \textbf{98.0} & \textbf{0.190} & $74.75\times$ \\
    WALL
    & 93.5 & 7.377
    & \textbf{97.5} & \textbf{0.375} & $19.67\times$ \\
    \bottomrule
  \end{tabular}}
  \caption{ExFlow with DINO-WM.
  Success is evaluated on 200 cases per task; timing uses
  50 fixed cases shared by both methods (seed 42).
  Online time denotes batch-amortized cumulative inference time
  $\bar{T}_{\mathrm{online}}$ on an RTX 5090, following
  Sec.~\ref{sec:efficiency-robustness}.}
  \label{tab:dinowm-candidate-budget}
\end{table}

\begin{table}[t]
  \centering
  {\setlength{\tabcolsep}{1.9pt}
  \small
  \begin{tabular}{@{}lrrrrr@{}}
    \toprule
    & \multicolumn{2}{c}{JEPA-WM+CEM}
    & \multicolumn{3}{c}{ExFlow} \\
    \cmidrule(lr){2-3}\cmidrule(lr){4-6}
    Task
    & \shortstack{Success\\(\%)}
    & \shortstack{Online time\\(s/case)}
    & \shortstack{Success\\(\%)}
    & \shortstack{Online time\\(s/case)}
    & Speedup \\
    \midrule
    Reach
    & 76.0 & 166.955
    & \textbf{89.0} & \textbf{1.352} & $123.49\times$ \\
    Reach-Wall
    & 44.0 & 171.082
    & \textbf{93.0} & \textbf{1.345} & $127.17\times$ \\
    \bottomrule
  \end{tabular}}
  \caption{ExFlow with JEPA-WM on MetaWorld under a common
  100-action budget.
  Success is evaluated on 100 episodes per task; timing uses
  50 fixed cases shared by both methods (seed 42).
  Online time denotes batch-amortized cumulative inference time
  $\bar{T}_{\mathrm{online}}$ on an RTX 5090, following
  Sec.~\ref{sec:efficiency-robustness}.}
  \label{tab:jepawm-metaworld}
\end{table}

\section{Conclusion}
\label{sec:conclusion}

ExFlow learns compact executable control plans by grounding both their execution interface and goal-conditioned proposal in predicted multi-step outcomes. Interface grounding trains the plan-to-action mapping under recursively generated histories, while proposal grounding optimizes the candidate distribution through complete world-model rollouts with this interface fixed. Stage-wise experiments on Reacher and PushT demonstrate complementary improvements in recursive rollout fidelity, candidate quality, and control success. Across five LeWM tasks, ExFlow achieves 98.37\% macro-average success and ranks first among all compared methods on every task. On four tasks, it delivers $61.8$--$84.0\times$ speedups over LeWM+CEM in batch-amortized cumulative online inference time. Further evaluations with DINO-WM and JEPA-WM demonstrate strong goal-reaching performance and efficient planning across distinct world-model architectures. Together, these results establish rollout-grounded learning of executable control plans as an effective framework unifying goal-directed proposal generation, feedback-responsive execution, and explicit world-model-based selection for efficient visual control.

{
    \linespread{0.96}\small
    \bibliographystyle{ieeenat_fullname}
    \bibliography{main}

\begin{thebibliography}{47}
\providecommand{\natexlab}[1]{#1}
\providecommand{\url}[1]{\texttt{#1}}
\expandafter\ifx\csname urlstyle\endcsname\relax
  \providecommand{\doi}[1]{doi: #1}\else
  \providecommand{\doi}{doi: \begingroup \urlstyle{rm}\Url}\fi

\bibitem[Ajay et~al.(2021)Ajay, Kumar, Agrawal, Levine, and
  Nachum]{ajay2021opal}
Anurag Ajay, Aviral Kumar, Pulkit Agrawal, Sergey Levine, and Ofir Nachum.
\newblock {OPAL}: Offline primitive discovery for accelerating offline
  reinforcement learning.
\newblock In \emph{International Conference on Learning Representations}, 2021.

\bibitem[Ajay et~al.(2023)Ajay, Du, Gupta, Tenenbaum, Jaakkola, and
  Agrawal]{ajay2023decisiondiffuser}
Anurag Ajay, Yilun Du, Abhi Gupta, Joshua~B. Tenenbaum, Tommi~S. Jaakkola, and
  Pulkit Agrawal.
\newblock Is conditional generative modeling all you need for decision making?
\newblock In \emph{International Conference on Learning Representations}, 2023.

\bibitem[Andrychowicz et~al.(2017)Andrychowicz, Wolski, Ray, Schneider, Fong,
  Welinder, McGrew, Tobin, Abbeel, and Zaremba]{andrychowicz2017her}
Marcin Andrychowicz, Filip Wolski, Alex Ray, Jonas Schneider, Rachel Fong,
  Peter Welinder, Bob McGrew, Josh Tobin, Pieter Abbeel, and Wojciech Zaremba.
\newblock Hindsight experience replay.
\newblock In \emph{Advances in Neural Information Processing Systems}, 2017.

\bibitem[Assran et~al.(2023)Assran, Duval, Misra, Bojanowski, Vincent, Rabbat,
  LeCun, and Ballas]{assran2023ijepa}
Mahmoud Assran, Quentin Duval, Ishan Misra, Piotr Bojanowski, Pascal Vincent,
  Michael Rabbat, Yann LeCun, and Nicolas Ballas.
\newblock Self-supervised learning from images with a joint-embedding
  predictive architecture.
\newblock In \emph{Proceedings of the IEEE/CVF Conference on Computer Vision
  and Pattern Recognition}, pages 15619--15629, 2023.

\bibitem[Bardes et~al.(2024)Bardes, Garrido, Ponce, Chen, Rabbat, LeCun,
  Assran, and Ballas]{bardes2024vjepa}
Adrien Bardes, Quentin Garrido, Jean Ponce, Xinlei Chen, Michael Rabbat, Yann
  LeCun, Mahmoud Assran, and Nicolas Ballas.
\newblock Revisiting feature prediction for learning visual representations
  from video.
\newblock \emph{Transactions on Machine Learning Research}, 2024.

\bibitem[Chen et~al.(2021)Chen, Lu, Rajeswaran, Lee, Grover, Laskin, Abbeel,
  Srinivas, and Mordatch]{chen2021decisiontransformer}
Lili Chen, Kevin Lu, Aravind Rajeswaran, Kimin Lee, Aditya Grover, Michael
  Laskin, Pieter Abbeel, Aravind Srinivas, and Igor Mordatch.
\newblock Decision transformer: Reinforcement learning via sequence modeling.
\newblock In \emph{Advances in Neural Information Processing Systems}, pages
  15084--15097, 2021.

\bibitem[Chen et~al.(2018)Chen, Rubanova, Bettencourt, and
  Duvenaud]{chen2018neuralode}
Ricky T.~Q. Chen, Yulia Rubanova, Jesse Bettencourt, and David~K. Duvenaud.
\newblock Neural ordinary differential equations.
\newblock In \emph{Advances in Neural Information Processing Systems}, 2018.

\bibitem[Chi et~al.(2023)Chi, Feng, Du, Xu, Cousineau, Burchfiel, and
  Song]{chi2023diffusionpolicy}
Cheng Chi, Siyuan Feng, Yilun Du, Zhenjia Xu, Eric Cousineau, Benjamin
  Burchfiel, and Shuran Song.
\newblock Diffusion policy: Visuomotor policy learning via action diffusion.
\newblock In \emph{Robotics: Science and Systems}, 2023.

\bibitem[Chi et~al.(2025)Chi, Xu, Feng, Cousineau, Du, Burchfiel, Tedrake, and
  Song]{chi2025diffusionpolicy}
Cheng Chi, Zhenjia Xu, Siyuan Feng, Eric Cousineau, Yilun Du, Benjamin
  Burchfiel, Russ Tedrake, and Shuran Song.
\newblock Diffusion policy: Visuomotor policy learning via action diffusion.
\newblock \emph{The International Journal of Robotics Research}, 44\penalty0
  (10--11):\penalty0 1684--1704, 2025.

\bibitem[Chua et~al.(2018)Chua, Calandra, McAllister, and Levine]{chua2018pets}
Kurtland Chua, Roberto Calandra, Rowan McAllister, and Sergey Levine.
\newblock Deep reinforcement learning in a handful of trials using
  probabilistic dynamics models.
\newblock In \emph{Advances in Neural Information Processing Systems}, 2018.

\bibitem[Ebert et~al.(2018)Ebert, Finn, Dasari, Xie, Lee, and
  Levine]{ebert2018visualforesight}
Frederik Ebert, Chelsea Finn, Sudeep Dasari, Annie Xie, Alex Lee, and Sergey
  Levine.
\newblock Visual foresight: Model-based deep reinforcement learning for
  vision-based robotic control.
\newblock \emph{arXiv preprint arXiv:1812.00568}, 2018.

\bibitem[Eysenbach et~al.(2019)Eysenbach, Gupta, Ibarz, and
  Levine]{eysenbach2019diayn}
Benjamin Eysenbach, Abhishek Gupta, Julian Ibarz, and Sergey Levine.
\newblock Diversity is all you need: Learning skills without a reward function.
\newblock In \emph{International Conference on Learning Representations}, 2019.

\bibitem[Florence et~al.(2022)Florence, Lynch, Zeng, Ramirez, Wahid, Downs,
  Wong, Lee, Mordatch, and Tompson]{florence2022ibc}
Pete Florence, Corey Lynch, Andy Zeng, Oscar~A. Ramirez, Ayzaan Wahid, Laura
  Downs, Adrian Wong, Johnny Lee, Igor Mordatch, and Jonathan Tompson.
\newblock Implicit behavioral cloning.
\newblock In \emph{Proceedings of the Conference on Robot Learning}, pages
  158--168, 2022.

\bibitem[Ghosh et~al.(2021)Ghosh, Gupta, Reddy, Fu, Devin, Eysenbach, and
  Levine]{ghosh2020gcsl}
Dibya Ghosh, Abhishek Gupta, Ashwin Reddy, Justin Fu, Coline Devin, Benjamin
  Eysenbach, and Sergey Levine.
\newblock Learning to reach goals via iterated supervised learning.
\newblock In \emph{International Conference on Learning Representations}, 2021.

\bibitem[Ha and Schmidhuber(2018)]{ha2018worldmodels}
David Ha and J{\"u}rgen Schmidhuber.
\newblock Recurrent world models facilitate policy evolution.
\newblock In \emph{Advances in Neural Information Processing Systems}, pages
  2451--2463. Curran Associates, Inc., 2018.

\bibitem[Hafner et~al.(2019)Hafner, Lillicrap, Fischer, Villegas, Ha, Lee, and
  Davidson]{hafner2019planet}
Danijar Hafner, Timothy Lillicrap, Ian Fischer, Ruben Villegas, David Ha,
  Honglak Lee, and James Davidson.
\newblock Learning latent dynamics for planning from pixels.
\newblock In \emph{Proceedings of the 36th International Conference on Machine
  Learning}, pages 2555--2565. PMLR, 2019.

\bibitem[Hafner et~al.(2020)Hafner, Lillicrap, Ba, and
  Norouzi]{hafner2020dreamer}
Danijar Hafner, Timothy Lillicrap, Jimmy Ba, and Mohammad Norouzi.
\newblock Dream to control: Learning behaviors by latent imagination.
\newblock In \emph{International Conference on Learning Representations}, 2020.

\bibitem[Hafner et~al.(2021)Hafner, Lillicrap, Norouzi, and
  Ba]{hafner2021dreamerv2}
Danijar Hafner, Timothy Lillicrap, Mohammad Norouzi, and Jimmy Ba.
\newblock Mastering atari with discrete world models.
\newblock In \emph{International Conference on Learning Representations}, 2021.

\bibitem[Hansen et~al.(2022)Hansen, Wang, and Su]{hansen2022tdmpc}
Nicklas Hansen, Xiaolong Wang, and Hao Su.
\newblock Temporal difference learning for model predictive control.
\newblock In \emph{Proceedings of the 39th International Conference on Machine
  Learning}, pages 8387--8406. PMLR, 2022.

\bibitem[Hansen et~al.(2024)Hansen, Su, and Wang]{hansen2024tdmpc2}
Nicklas Hansen, Hao Su, and Xiaolong Wang.
\newblock {TD-MPC2}: Scalable, robust world models for continuous control.
\newblock In \emph{International Conference on Learning Representations}, 2024.

\bibitem[Hansen-Estruch et~al.(2023)Hansen-Estruch, Kostrikov, Janner,
  {Grudzien Kuba}, and Levine]{hansenestruch2023idql}
Philippe Hansen-Estruch, Ilya Kostrikov, Michael Janner, Jakub {Grudzien Kuba},
  and Sergey Levine.
\newblock {IDQL}: Implicit q-learning as an actor-critic method with diffusion
  policies.
\newblock \emph{arXiv preprint arXiv:2304.10573}, 2023.

\bibitem[Ho et~al.(2020)Ho, Jain, and Abbeel]{ho2020ddpm}
Jonathan Ho, Ajay Jain, and Pieter Abbeel.
\newblock Denoising diffusion probabilistic models.
\newblock In \emph{Advances in Neural Information Processing Systems}, pages
  6840--6851, 2020.

\bibitem[Janner et~al.(2019)Janner, Fu, Zhang, and Levine]{janner2019mbpo}
Michael Janner, Justin Fu, Marvin Zhang, and Sergey Levine.
\newblock When to trust your model: Model-based policy optimization.
\newblock In \emph{Advances in Neural Information Processing Systems}, 2019.

\bibitem[Janner et~al.(2021)Janner, Li, and
  Levine]{janner2021trajectorytransformer}
Michael Janner, Qiyang Li, and Sergey Levine.
\newblock Offline reinforcement learning as one big sequence modeling problem.
\newblock In \emph{Advances in Neural Information Processing Systems}, pages
  1273--1286, 2021.

\bibitem[Li et~al.(2026)Li, Li, Maeda, Ogawa, and Haseyama]{li2026predictive}
Wenyuan Li, Guang Li, Keisuke Maeda, Takahiro Ogawa, and Miki Haseyama.
\newblock Predictive but not plannable: {RC-aux} for latent world models.
\newblock In \emph{Neural Information Processing Systems (NeurIPS)}, 2026.

\bibitem[Lipman et~al.(2023)Lipman, Chen, Ben-Hamu, Nickel, and
  Le]{lipman2023flowmatching}
Yaron Lipman, Ricky T.~Q. Chen, Heli Ben-Hamu, Maximilian Nickel, and Matt Le.
\newblock Flow matching for generative modeling.
\newblock In \emph{International Conference on Learning Representations}, 2023.

\bibitem[Liu et~al.(2023)Liu, Gong, and Liu]{liu2023rectifiedflow}
Xingchao Liu, Chengyue Gong, and Qiang Liu.
\newblock Flow straight and fast: Learning to generate and transfer data with
  rectified flow.
\newblock In \emph{International Conference on Learning Representations}, 2023.

\bibitem[Lynch et~al.(2020)Lynch, Khansari, Xiao, Kumar, Tompson, Levine, and
  Sermanet]{lynch2020latentplans}
Corey Lynch, Mohi Khansari, Ted Xiao, Vikash Kumar, Jonathan Tompson, Sergey
  Levine, and Pierre Sermanet.
\newblock Learning latent plans from play.
\newblock In \emph{Proceedings of the Conference on Robot Learning}, pages
  1113--1132, 2020.

\bibitem[Maes et~al.(2026)Maes, Le~Lidec, Scieur, LeCun, and
  Balestriero]{maes2026lewm}
Lucas Maes, Quentin Le~Lidec, Damien Scieur, Yann LeCun, and Randall
  Balestriero.
\newblock {LeWorldModel}: Stable end-to-end joint-embedding predictive
  architecture from pixels.
\newblock In \emph{Neural Information Processing Systems (NeurIPS)}, 2026.

\bibitem[Nagabandi et~al.(2018)Nagabandi, Kahn, Fearing, and
  Levine]{nagabandi2018dynamics}
Anusha Nagabandi, Gregory Kahn, Ronald~S. Fearing, and Sergey Levine.
\newblock Neural network dynamics for model-based deep reinforcement learning
  with model-free fine-tuning.
\newblock In \emph{2018 IEEE International Conference on Robotics and
  Automation}, pages 7559--7566, 2018.

\bibitem[Nguyen et~al.(2026)Nguyen, Xu, and Huang]{nguyen2026gcidm}
Hoang Nguyen, Xiaohao Xu, and Xiaonan Huang.
\newblock Latent geometry beyond search: Amortizing planning in world models.
\newblock \emph{arXiv preprint arXiv:2605.08732}, 2026.

\bibitem[Pathak et~al.(2017)Pathak, Agrawal, Efros, and
  Darrell]{pathak2017curiosity}
Deepak Pathak, Pulkit Agrawal, Alexei~A. Efros, and Trevor Darrell.
\newblock Curiosity-driven exploration by self-supervised prediction.
\newblock In \emph{Proceedings of the 34th International Conference on Machine
  Learning}, pages 2778--2787, 2017.

\bibitem[Pertsch et~al.(2021)Pertsch, Lee, and Lim]{pertsch2021spirl}
Karl Pertsch, Youngwoon Lee, and Joseph~J. Lim.
\newblock Accelerating reinforcement learning with learned skill priors.
\newblock In \emph{Proceedings of the 2020 Conference on Robot Learning}, pages
  188--204, 2021.

\bibitem[Rubinstein and Kroese(2004)]{rubinstein2004cem}
Reuven~Y. Rubinstein and Dirk~P. Kroese.
\newblock \emph{The Cross-Entropy Method: A Unified Approach to Combinatorial
  Optimization, Monte-Carlo Simulation and Machine Learning}.
\newblock Springer, 2004.

\bibitem[Schaul et~al.(2015)Schaul, Horgan, Gregor, and Silver]{schaul2015uvfa}
Tom Schaul, Daniel Horgan, Karol Gregor, and David Silver.
\newblock Universal value function approximators.
\newblock In \emph{Proceedings of the 32nd International Conference on Machine
  Learning}, pages 1312--1320, 2015.

\bibitem[Schrittwieser et~al.(2020)Schrittwieser, Antonoglou, Hubert, Simonyan,
  Sifre, Schmitt, Guez, Lockhart, Hassabis, Graepel, Lillicrap, and
  Silver]{schrittwieser2020muzero}
Julian Schrittwieser, Ioannis Antonoglou, Thomas Hubert, Karen Simonyan,
  Laurent Sifre, Simon Schmitt, Arthur Guez, Edward Lockhart, Demis Hassabis,
  Thore Graepel, Timothy Lillicrap, and David Silver.
\newblock Mastering atari, go, chess and shogi by planning with a learned
  model.
\newblock \emph{Nature}, 588\penalty0 (7839):\penalty0 604--609, 2020.

\bibitem[Sharma et~al.(2020)Sharma, Gu, Levine, Kumar, and
  Hausman]{sharma2020dads}
Archit Sharma, Shixiang Gu, Sergey Levine, Vikash Kumar, and Karol Hausman.
\newblock Dynamics-aware unsupervised discovery of skills.
\newblock In \emph{International Conference on Learning Representations}, 2020.

\bibitem[Sochopoulos et~al.(2025)Sochopoulos, Malkin, Tsagkas, Moura, Gienger,
  and Vijayakumar]{sochopoulos2025cot}
Andreas Sochopoulos, Nikolay Malkin, Nikolaos Tsagkas, Joao Moura, Michael
  Gienger, and Sethu Vijayakumar.
\newblock Fast flow-based visuomotor policies via conditional optimal transport
  couplings.
\newblock In \emph{Proceedings of The 9th Conference on Robot Learning}, pages
  3357--3377. PMLR, 2025.

\bibitem[Song et~al.(2021)Song, Sohl-Dickstein, Kingma, Kumar, Ermon, and
  Poole]{song2021scoresde}
Yang Song, Jascha Sohl-Dickstein, Diederik~P. Kingma, Abhishek Kumar, Stefano
  Ermon, and Ben Poole.
\newblock Score-based generative modeling through stochastic differential
  equations.
\newblock In \emph{International Conference on Learning Representations}, 2021.

\bibitem[Sutton et~al.(1999)Sutton, Precup, and Singh]{sutton1999options}
Richard~S. Sutton, Doina Precup, and Satinder Singh.
\newblock Between {MDPs} and semi-{MDPs}: A framework for temporal abstraction
  in reinforcement learning.
\newblock \emph{Artificial Intelligence}, 112\penalty0 (1--2):\penalty0
  181--211, 1999.

\bibitem[Tassa et~al.(2012)Tassa, Erez, and Todorov]{tassa2012trajectory}
Yuval Tassa, Tom Erez, and Emanuel Todorov.
\newblock Synthesis and stabilization of complex behaviors through online
  trajectory optimization.
\newblock In \emph{2012 IEEE/RSJ International Conference on Intelligent Robots
  and Systems}, pages 4906--4913, 2012.

\bibitem[Terver et~al.(2026)Terver, Yang, Ponce, Bardes, and
  LeCun]{terver2026jepawm}
Basile Terver, Tsung-Yen Yang, Jean Ponce, Adrien Bardes, and Yann LeCun.
\newblock What drives success in physical planning with joint-embedding
  predictive world models?
\newblock \emph{Transactions on Machine Learning Research}, 2026.

\bibitem[Tong et~al.(2024)Tong, Fatras, Malkin, Huguet, Zhang, Rector-Brooks,
  Wolf, and Bengio]{tong2024cfm}
Alexander Tong, Kilian Fatras, Nikolay Malkin, Guillaume Huguet, Yanlei Zhang,
  Jarrid Rector-Brooks, Guy Wolf, and Yoshua Bengio.
\newblock Improving and generalizing flow-based generative models with
  minibatch optimal transport.
\newblock \emph{Transactions on Machine Learning Research}, 2024.

\bibitem[Wang et~al.(2023)Wang, Hunt, and Zhou]{wang2023diffusionql}
Zhendong Wang, Jonathan~J. Hunt, and Mingyuan Zhou.
\newblock Diffusion policies as an expressive policy class for offline
  reinforcement learning.
\newblock In \emph{International Conference on Learning Representations}, 2023.

\bibitem[Williams et~al.(2016)Williams, Drews, Goldfain, Rehg, and
  Theodorou]{williams2016mppi}
Grady Williams, Paul Drews, Brian Goldfain, James~M. Rehg, and Evangelos~A.
  Theodorou.
\newblock Aggressive driving with model predictive path integral control.
\newblock In \emph{2016 IEEE International Conference on Robotics and
  Automation}, pages 1433--1440, 2016.

\bibitem[Zeng et~al.(2021)Zeng, Florence, Tompson, Welker, Chien, Attarian,
  Armstrong, Krasin, Duong, Sindhwani, and Lee]{zeng2021transporter}
Andy Zeng, Pete Florence, Jonathan Tompson, Stefan Welker, Jonathan Chien,
  Maria Attarian, Travis Armstrong, Ivan Krasin, Dan Duong, Vikas Sindhwani,
  and Johnny Lee.
\newblock Transporter networks: Rearranging the visual world for robotic
  manipulation.
\newblock In \emph{Proceedings of the Conference on Robot Learning}, pages
  726--747, 2021.

\bibitem[Zhou et~al.(2025)Zhou, Pan, LeCun, and Pinto]{zhou2025dinowm}
Gaoyue Zhou, Hengkai Pan, Yann LeCun, and Lerrel Pinto.
\newblock {DINO-WM}: World models on pre-trained visual features enable
  zero-shot planning.
\newblock In \emph{Proceedings of the 42nd International Conference on Machine
  Learning}, pages 79115--79135. PMLR, 2025.

\end{thebibliography}
}

\end{document}